\documentclass[conference]{IEEEtran}
\usepackage{times}
\usepackage{amsmath}
\usepackage{amssymb}

\usepackage[numbers,sort&compress]{natbib}
\usepackage{multicol}

\usepackage{listings}
\usepackage{xcolor}
\usepackage{graphicx}
\usepackage{algorithm}
\usepackage{algpseudocode}
\usepackage{booktabs}

\usepackage{array}
\usepackage{tcolorbox}
\usepackage{titletoc}

\makeatletter
\let\labelindent\relax
\makeatother
\usepackage{enumitem}
\usepackage{pdfpages}
\usepackage[bookmarks=true]{hyperref}
\lstdefinestyle{pydata}{
  basicstyle=\ttfamily\footnotesize,
  columns=fixed,
  keepspaces=true,
  showstringspaces=false,
  frame=none,
  numbers=none,
  breaklines=true,
  backgroundcolor=\color{gray!10},
  xleftmargin=2pt,
  xrightmargin=2pt,
  aboveskip=4pt,
  belowskip=4pt,
  emph={id,type,description,content,condition,verification_condition},
  emphstyle=\bfseries,
  emph={[2]add_fact, add_effect},
  emphstyle={[2]\itshape},
  emph={[3]None},
  emphstyle={[3]\color{gray}}
}

\hypersetup{
    colorlinks=true,
    linkcolor=[RGB]{70,130,210},
    citecolor=[RGB]{50, 205, 50},
    urlcolor=[RGB]{70,130,210},
    pdfauthor={Anonymous},
    pdftitle={Adaptability-Aware Task and Motion Planning for Reliable Execution under Uncertainty},
    pdfsubject={Robotics, Planning},
    pdfkeywords={robotics;mobile manipulation;TAMP;adaptability;uncertainty}
}

\begin{document}
\bstctlcite{IEEEexample:BSTcontrol}

\title{
Adaptability-Aware Task and Motion Planning for Reliable Execution under Uncertainty
}

\author{
\authorblockN{
Anxing Xiao,
David Hsu
}
\authorblockA{
School of Computing, National University of Singapore
}
\vspace{-3.5em}
}

\maketitle

\begin{abstract}

We consider task and motion planning (TAMP) under uncertain state estimates and action outcomes. Nominal feasibility alone does not predict closed-loop performance when execution involves sensing and repair. We propose adaptability-aware TAMP as a new formulation to find nominally feasible plans with low expected execution costs under a fixed sensing-and-repair strategy. 
We hypothesize that adaptability depends jointly on tolerating unresolved uncertainty and correcting observed deviations, and can be efficiently estimated without explicitly solving execution-time replanning.
To achieve this, we perform parallel Monte Carlo rollouts with local approximations of observation-conditioned parameter repairs. This estimate guides plan ranking and refinement toward more adaptable plans, achieving reliable execution under uncertainty. Preliminary simulation experiments on packing and mobile manipulation provide initial evidence of the effectiveness of adaptability estimation and suggest that incorporating it into TAMP improves closed-loop execution performance over several baselines.

\end{abstract}

\IEEEpeerreviewmaketitle

\section{Introduction}
\begin{figure}[t]
 \vspace{0.1cm}
  \centering
  \includegraphics[width=0.97\linewidth]{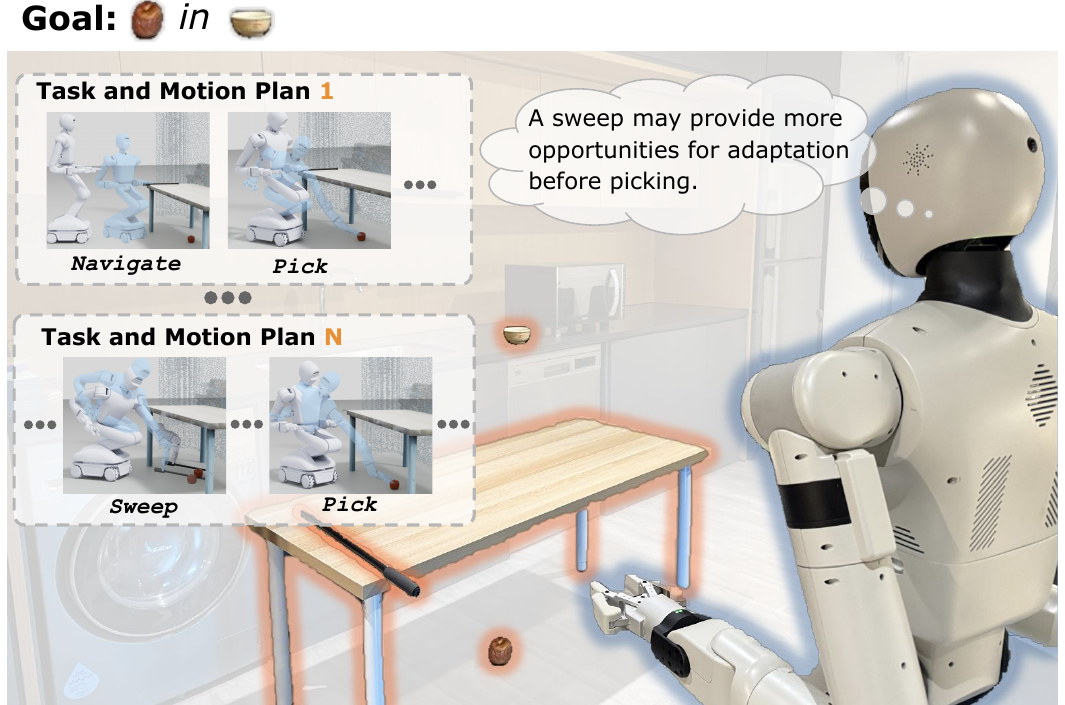}
  \vspace{-0.3cm}
  \caption{
  Illustration of a robot transferring an apple from the ground to a bowl. Different plans may exhibit varying adaptability under uncertainty.
}
  \label{fig:teaser}
\vspace{-0.6cm}
\end{figure}

Robots in constrained environments must choose actions whose geometric consequences remain compatible with later steps.
Task and motion planning (TAMP) couples these discrete decisions with continuous geometric reasoning~\cite{toussaint2015logic,garrett2020pddlstream,garrett2021integrated}.
Realistic open-world settings involve substantial state estimation and execution uncertainty, particularly in mobile manipulation.
To maintain tractability, many TAMP systems generate nominal plans using deterministic state estimates and action outcomes, then either execute them open-loop \cite{shen2026tiptop} or re-estimate the state and repair remaining actions during execution \cite{garrett2020online, curtis2022long, pan2024task}. 
However, \textit{under the same sensing-and-repair strategy, different nominal plans may exhibit different closed-loop performance under uncertainty}. Considering the task in Fig.~\ref{fig:teaser}, the robot must place the apple in the bowl. Many feasible plans may differ in action sequences or continuous parameters.
Direct picking may reduce motion costs, but the table may occlude the apple during state re-estimation before grasping.
Sweeping first may alleviate occlusion, depending on the sweeping parameters, which affect both sweep robustness and subsequent observation opportunities.
This raises a question: \textit{can we predict the closed-loop performance of nominal task and motion plans before execution?}

Previous work seeks to improve closed-loop performance from two main perspectives: evaluating open-loop robustness through expected constraint satisfaction \cite{hadfield2015modular,adu2021probabilistic}, and enhancing visibility through either belief-space preconditions \cite{kaelbling2013integrated,kaelbling2016implicit} or the insertion of information-gathering actions \cite{yuan2026won,chintalapudi2026visibility}.
In this work, we analyze the sensing-and-repair strategy from a more principled perspective, and hypothesize that \textit{closed-loop execution performance depends jointly on a plan's ability to tolerate unobserved uncertainty and adapt to observed deviations, rather than on robustness or visibility alone}. 
We characterize this joint capability as \emph{adaptability}, with more adaptable plans achieving lower expected execution costs.
Following the motivation of feedback-aware motion planning, which analytically evaluates trajectories with feedback controllers under uncertainty \cite{vandenberg2011lqg}, we hypothesize that \textit{TAMP's hierarchical structure and constraint dependencies can facilitate adaptability estimation under feedback repair}.

Building on this perspective, we develop an efficient method for estimating adaptability through parallel Monte Carlo rollouts that sample state uncertainty and action disturbances, predict available observations, and approximate observation-conditioned repairs of the remaining parameters.
Parameter repair within the same task skeleton is locally approximated using quadratic programs derived from geometric constraints.
The resulting constraint violation estimate captures a plan's performance under unresolved uncertainty and after observation-conditioned repair.
This estimate enables adaptability-aware task and motion planning through either ranking or refinement for reliable execution under uncertainty. 

We conduct preliminary experiments on packing and mobile manipulation tasks to evaluate our hypothesis and proposed approach. The results provide initial evidence that our adaptability estimator predicts closed-loop execution performance more accurately than alternative metrics, and that incorporating adaptability into TAMP improves execution performance without substantially sacrificing efficiency.

\section{Related Work}

\noindent\textbf{Task and Motion Planning under Uncertainty}
Task and motion planning (TAMP) integrates symbolic task reasoning with geometric and kinematic constraints \cite{toussaint2015logic, garrett2020pddlstream, garrett2021integrated, shen2024differentiable}.
Directly applying general-purpose POMDP solvers~\cite{somani2013despot,hoerger2026vectorized} to long-horizon TAMP is computationally challenging. Many methods assume deterministic state estimates and action models, relying on open-loop execution~\cite{garrett2020pddlstream,hartmann2022long,shen2026tiptop} or execution-time state re-estimation with replanning or plan repair~\cite{kaelbling2013integrated,kaelbling2016implicit,curtis2022long,pan2024task}.
Uncertainty-aware approaches infer continuous parameters through probabilistic constraints~\cite{adu2021probabilistic} or compute stochastic task and motion policies using predefined transition models~\cite{shah2020anytime}. LOFT learns probabilistic symbolic operators and then determinizes them for planning~\cite{silver2021learning}.
Belief-space TAMP addresses information gathering through abstract belief representations with determinized dynamics \cite{kaelbling2013integrated, hadfield2015modular, garrett2020online} or online-learned belief-space dynamics of closed-loop controllers \cite{curtis2024partially}.
However, discretizing continuous action parameters and constructing abstract belief-space transition models can be inefficient for geometrically constrained tasks such as packing.
Alternatively, belief-space trajectory tree optimization~\cite{phiquepal2026optimizing} explicitly represents a finite set of hypotheses, with computational cost increasing as more contingencies are modeled.
A practical strategy augments nominal TAMP plans with closed-loop behaviors \cite{pan2024task} or information-gathering actions \cite{yuan2026won, chintalapudi2026visibility}.
Following this paradigm, we introduce a principled framework for characterizing execution-time performance under uncertainty with a fixed sensing-and-repair strategy and demonstrate its efficient estimation by exploiting plan structure and parallelism.

\noindent\textbf{Feedback-Aware Motion Planning and Control}
Feedback-aware motion planning anticipates the effects of sensing and control during execution.
Belief-space approaches propagate uncertainty through motion and observation models to evaluate or optimize motion plans under partial observability \cite{prentice2009belief, platt2010belief}.
LQG-MP analytically evaluates RRT-generated trajectories under a fixed state estimator and feedback controller \cite{vandenberg2011lqg}.
Other approaches include chance-constrained planning \cite{luders2010chance}, robust model predictive control \cite{mayne2006robust}, and funnel-based planning with certified feedback controllers \cite{majumdar2017funnel}.
Inspired by this planning-for-execution perspective, we extend predictive feedback evaluation to TAMP by exploiting its hierarchical structure and task-specific constraints.
We estimate the robustness of constraints with unresolved uncertainty and the repairability of constraints whose uncertainties can be resolved through observations, enabling nominally feasible plans to be compared and refined based on estimated closed-loop execution cost.

\section{Problem Formulation}

We consider task and motion planning under uncertainty with a set of parameterized skills $\mathcal A$, where each action $a\in\mathcal A$ has parameters $\theta_a$.
Let $x_t$ denote the robot and environment state, $b_t$ its belief, and $G$ the task goal set.
Stochastic state transitions and observations are governed by $T(x_{t+1}\mid x_t,a_t(\theta_t))$ and $Z(o_t\mid x_t)$, respectively.

\noindent\textbf{Nominal Plans and Execution
}
We consider a deterministic nominal TAMP problem using the most likely state estimate and nominal action outcomes.
Following \cite{shen2024differentiable}, we seek a task skeleton $\pi=(a_1,\ldots,a_N)$ and its continuous parameters $\theta=(\theta_1,\ldots,\theta_N)$ that achieve the goal $G$ while satisfying the constraints $\mathcal C_\pi$ induced by $\pi$.
Each constraint $c\in\mathcal C_\pi$ depends on a subset of plan parameters $\theta_{\operatorname{scope}(c)}$ and the predicted nominal state $\bar x_{t(c)}$ at which it applies: $J_c(\bar x_{t(c)},\theta_{\operatorname{scope}(c)})<\epsilon_c$.
Here, $J_c$ measures constraint violation and $\epsilon_c$ is its tolerance.
These constraints include kinematics, collision avoidance, and contact conditions.
Nominal TAMP generates feasible plans:

\begingroup
\setlength{\abovedisplayskip}{4pt}
\setlength{\belowdisplayskip}{4pt}
\setlength{\abovedisplayshortskip}{4pt}
\setlength{\belowdisplayshortskip}{4pt}
\begin{equation}
\begin{aligned}
p(\pi,\theta\mid\bar{x}_0,G)
\propto &
\exp\left(-C_{\mathrm{nom}}(\pi,\theta;\bar{x}_0)\right)\\
&\cdot
\mathbb{I}_{\operatorname{SymValid}(\pi,\bar{x}_0,G)}
\prod_{c\in\mathcal C_\pi}
\mathbb{I}_{\substack{
J_c(\bar{x}_{t(c)},\theta_{\operatorname{scope}(c)})
<\epsilon_c
}}.
\end{aligned}
\label{eq:nominal_tamp_sampling}
\end{equation}
\endgroup

Here, $C_{\mathrm{nom}}$ denotes a soft cost, while $\operatorname{SymValid}$ enforces symbolic preconditions, effects, and goal satisfaction.
The nominal solver searches over task skeletons and solves the resulting constraint satisfaction problems (CSPs) through sampling \cite{toussaint2024nlp,gimenez2026cross} or differentiable optimization \cite{shen2024differentiable}.

\noindent\textbf{Adaptability of a Nominal Plan}
During execution, a fixed re-estimation and replanning strategy $\mu$ uses new observations to update the state estimate and repair the remaining continuous parameters, reusing previous sampling distributions or optimization solutions.
If repair fails within the search budget, $\mu$ invokes full TAMP replanning.
Let $\tau\sim p_\mu(\tau\mid P,b_0,T,Z)$ denote the stochastic execution history of plan $P=(\pi,\theta)$ under initial state uncertainty, action disturbances, and observation uncertainty.
%
We call a plan $P$ \textbf{adaptable} if its expected execution cost is low:

\begin{equation}
J_{\mathrm{CL}}(P)
=
\mathbb E_{\tau\sim
p_\mu(\tau\mid P,b_0, T, Z)}
[C(\tau)],
\label{eq:closed_loop_cost}
\end{equation}

where $C$ combines motion costs and constraint violation penalties.
We formulate \textbf{adaptability-aware TAMP} as finding a nominally feasible plan that minimizes the expected execution cost under a fixed closed-loop strategy:
%
$\arg\min_{P\in\mathcal P_{\mathrm{nom}}} J_{\mathrm{CL}}(P)$, where $\mathcal P_{\mathrm{nom}}$ is the set of nominally feasible plans.

\section{Methods}

We propose adaptability-aware TAMP, a framework considering both nominal constraint feasibility and execution reliability under uncertainty with observation-conditioned replanning.
Deterministic state estimates and transition models enable nominal planning of action sequences and continuous geometric parameters (e.g., robot poses, configurations, and trajectories).
Parallelized Monte Carlo sampling estimates adaptability by evaluating constraint violations under unresolved uncertainty and repairability under observation-resolvable uncertainty.
The estimated execution cost guides plan selection or refinement via further optimization.

\subsection{Nominal Task and Motion Planning}
\label{subsec:tamp}
Following~\cite{shen2024differentiable,gimenez2026cross}, we use a sequence-then-satisfy approach to TAMP. Each PDDL-style operator specifies symbolic preconditions and effects, continuous parameters, and geometric constraints.
Starting from the symbolic state induced by the most likely state $\bar{x}_0$, the task planner uses forward breadth-first search to generate a set $\Pi$ of skeletons that reach $G$ under nominal effects.
Each skeleton $\pi \in \Pi$ induces a constraint satisfaction problem over its continuous parameters $\theta$, with constraints $\mathcal C_\pi$.
We solve it using Stein variational CMA-ES (SV-CMA-ES)~\cite{braun2025stein}, whose search populations can find distinct feasible parameter assignments for the same skeleton.
We initially prioritize shorter skeletons, exploring longer ones if no feasible parameters are found within the generation and retry limits.
Once a feasible plan is found, we favor skeletons with fewer search attempts or feasible solutions until the target solution count or time limit is reached.
This yields diversity in both action sequences and continuous parameters.
See Sec.~\ref{sec:exps} for domain-specific details and implementations.

\begin{figure}[t]
 \vspace{0.1cm}
  \centering
  \includegraphics[width=0.94\linewidth]{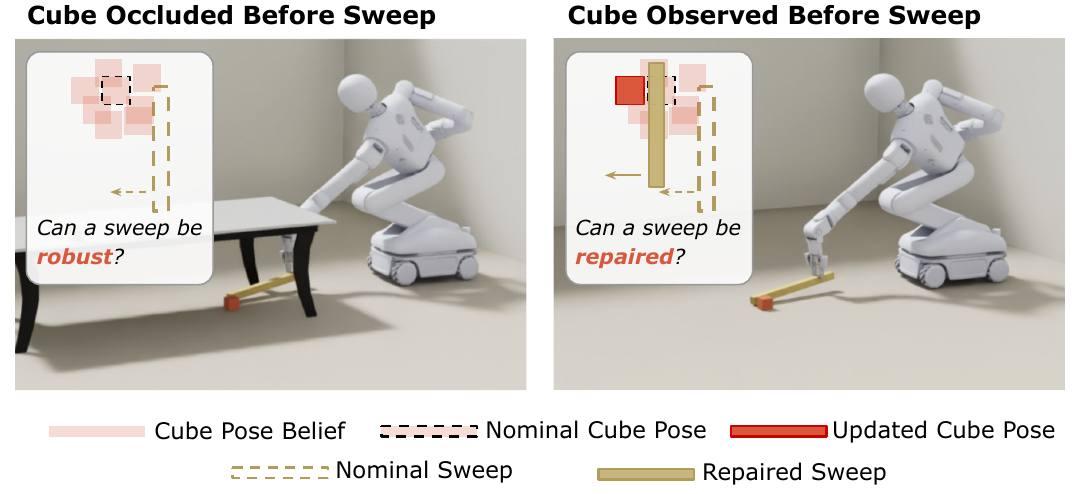}
  \vspace{-0.3cm}
  \caption{\textbf{Illustration of Robustness and Repairability}. Robust sweeps may tolerate unobserved uncertainty. Repaired sweeps adapt to observed deviations.
  }
  \label{fig:sweep}
\vspace{-0.7cm}
\end{figure}

\subsection{Observation-Conditioned Execution under Uncertainty}
Given a nominally feasible plan $P=(\pi,\theta)$ with actions $a_1(\theta_1),\ldots,a_N(\theta_N)$, we evaluate $J_{\mathrm{CL}}(P)$ under execution policy $\mu$ with stochastic transition $T$ and observation model $Z$.
For an execution history $\tau$, the cost $C(\tau)=\sum_t C_t(\tau)$ combines motion costs and constraint violation penalties, with each tested constraint contributing $\mathbb I[J_c\geq\epsilon_c]$.
Since violation penalties dominate motion costs, we focus on constraint violation costs below.
Before executing $a_t$, the robot can request measurements of all current state variables relevant to the remaining constraints ($c\in\mathcal C_\pi$ with $t(c)\ge t$), or select a subset using $b_t$ and the plan~\cite{kaelbling2013integrated}.
Let $M_t$ be the random set of indices of the requested variables that the sensor observes at step $t$.
The scene and sensor configuration determine the observed subset $M_t$, and under state-dependent perfect observation, $o_t$ reveals its exact values.
If $M_t$ is empty, the robot retains its commands; otherwise, $\mu$ updates the belief and may repair $\theta_{t:N}$.
Given the pre-observation history $h_t$, let $p_t(m)=\Pr_\mu(M_t=m\mid h_t,P)$ denote the probability of observing exactly subset $m$.
The remaining closed-loop cost:
\begin{equation}
  \mathbb E_\mu[C(\tau)\mid h_t,P]
  = \sum_m p_t(m)\,\mathbb E_\mu[C(\tau)\mid h_t,P,M_t=m].
  \label{eq:observation_branches}
\end{equation}
The joint probabilities $p_t(m)$ capture correlations in observability, while conditional costs reflect the resulting commands.
Feasibility may be maintained despite uncertainty (\emph{robustness}) or restored through observation-enabled corrections (\emph{repairability}).

\begin{algorithm}[t]
\caption{Adaptability Estimation}\label{alg:estimate}
\footnotesize
\thinmuskip=1mu
\algrenewcommand{\algorithmicindent}{1em}
\begin{algorithmic}[1]
\Require Nominal plan~$P=(\pi,\theta)$, initial belief~$b_0$,
  sampled scenarios~$\Omega$
\State $(X,B)\gets\Call{Initialize}{b_0,\Omega}$ \Comment{Sampled states and beliefs}
\State $\Theta\gets(\theta)_{i=1}^{S}$,\quad $\widehat J\gets 0$ \Comment{Plan parameters per rollout}
\For{$t=1,\ldots,N$}
  \State $(B,I)\gets\Call{ObserveAndUpdate}{X,B,a_t,\Theta_t,\Omega_t}$ \Comment{Repair set $I$}
  \If{$I\ne\varnothing$}
    \State $\Theta_{I,t:N}\gets\Theta_{I,t:N}+\Call{BatchSolveRepairQPs}{P,t,B_I,\Theta_I}$
  \EndIf
  \State $(X,B,V_t)\gets\Call{ForwardAndCheck}{X,B,a_t(\Theta_t),\Omega_t}$ \Comment{Violations}
  \State $\widehat J\gets\widehat J+\frac{1}{S}\sum_{i=1}^S\sum_{c:\,t(c)=t}(V_t)_{ic}$
\EndFor
\State \Return $\widehat J$
\end{algorithmic}
\end{algorithm}

\subsection{Monte Carlo Surrogate for Adaptability}
We sample $S$ scenarios $\Omega=(\omega^1,\ldots,\omega^S)$ to estimate the expected closed-loop execution cost $J_{\mathrm{CL}}(P)$ of a candidate plan $P$. Each scenario specifies an initial state drawn from $b_0$, action disturbances, and any sensor noise. At each checkpoint in rollout $i$, the observation model $Z$ generates an observation from the sampled state $x_t^i$, yielding one of the outcomes in~\eqref{eq:observation_branches}.
We estimate robustness by holding the nominal parameters $\theta$ fixed. To estimate adaptability, we use the observations to update $b_t^i$ and repair the remaining parameters on the same skeleton $\pi$. The mean cost of these closed-loop rollouts approximates $J_{\mathrm{CL}}(P)$.

\subsubsection{Repair Approximation}
When a measurement updates the state estimate in rollout $i$, we approximate the repair that SV-CMA-ES would make on the fixed skeleton $\pi$. We use one correction $u$ to the remaining parameters $\theta_{t:N}$ and one nonnegative slack $\xi_c$ for each remaining constraint $c$. Let $\delta x_t^i=\hat x_t^i-\bar x_t$ be the change from the nominal state to the updated estimate. With each inequality $J_c-\epsilon_c<0$ linearized about the nominal plan, a simple QP repair model is
\begin{equation}
\begin{aligned}
  \min_{u\in\mathcal U_t,\,\xi\geq 0}\quad
    &\|u\|_2^2 + \sum_{c}\xi_c^2\\
  \mathrm{s.t.}\quad &\bar J_c-\epsilon_c+A_c\,\delta x_t^i+B_c u\leq\xi_c,\\
    &\forall c\in\mathcal C_\pi\text{ with }t(c)\geq t .
\end{aligned}
\label{eq:local_repair}
\end{equation}
Here $\bar J_c$ is the nominal value of $J_c$, $A_c$ and $B_c$ are its Jacobians with respect to the state and adjustable parameters, and $\mathcal U_t$ bounds the correction. We check the proposed command against the original constraints at the updated state estimate and keep the previous command if the check fails.

\subsubsection{Adaptability Estimation}
Algorithm~\ref{alg:estimate} evaluates each constraint $c\in\mathcal C_\pi$ across $S$ rollouts.
In rollout $i$, $x^i_{t(c)}$ denotes the sampled state when $c$ is evaluated, and $\theta^i_{\operatorname{scope}(c)}$ contains the associated parameters, including accepted QP repairs.
The estimated constraint violation probability is
\begin{equation}
  \widehat p_c = \frac{1}{S}\sum_{i=1}^S
  \underbrace{\mathbb I\!\left[
    J_c(x^i_{t(c)},\theta^i_{\operatorname{scope}(c)})\geq\epsilon_c
  \right]}_{v_c^i}.
  \label{eq:robustness}
\end{equation}
With unit violation penalties, each rollout incurs a cost $C(\tilde\tau^i)=\sum_{c\in\mathcal C_\pi}v_c^i$, where $\tilde\tau^i$ is its execution history under the repair policy.
Averaging over rollouts gives the constraint-based estimate of~\eqref{eq:closed_loop_cost},
\begin{equation}
  \widehat J_{\mathrm{CL}}(P;\Omega)
  = \sum_{c\in\mathcal C_\pi}\widehat p_c.
  \label{eq:mc_execution_cost}
\end{equation}

The score estimates how many constraints the robot violates per execution after accounting for the repairs it can make.
Two plans may be equally robust with fixed commands, yet one can score lower if it reveals a disturbance early enough for the robot to prevent a violation.

\subsection{Adaptability-Aware Task and Motion Planning}
We use the estimated closed-loop execution cost to rank feasible plans or refine their continuous parameters, as shown in Algorithm~\ref{alg:adatamp}.

\noindent\textbf{Adaptability-Ranked Task and Motion Planning}
It evaluates up to $K$ nominally feasible plans $\mathcal P\subseteq\mathcal P_{\mathrm{nom}}$.
For each plan $P$, \textsc{Score} estimates its execution cost $J_{CL}(P)$ using $S$ rollouts via Algorithm~\ref{alg:estimate}.
We select the plan with the lowest estimated cost and retain its search populations $\eta_P$ to warm-start execution-time SV-CMA-ES repairs.

\noindent\textbf{Adaptability-Refined Task and Motion Planning}
It selects the $L$ nominally feasible plans with the
lowest estimated closed-loop cost. For each plan $P=(\pi,\theta)$, we fix
$\pi$ and resume SV-CMA-ES from its saved populations to minimize
$\widehat J_{\mathrm{CL}}(P)$ over nominally feasible $\theta$ within a time budget $\Delta t$ per plan.
We replace each starting plan with its refined candidate, evaluate the refined
plans on independent validation rollouts, and return the plan with the lowest
estimated validation cost.

\begin{algorithm}[t]
\caption{Adaptability-aware TAMP}\label{alg:adatamp}
\footnotesize
\begin{algorithmic}[1]
\Require Nominal initial state~$\bar x_0$, goal ~$G$, initial belief~$b_0$,
  candidate limit~$K$, plans to refine~$L$, number of rollouts~$S$,
  validation rollouts per plan~$S_{\rm val}$, refinement time per plan~$\Delta t$
\State $(\mathcal P,\{\eta_P\})\gets\Call{NominalSearch}{\bar x_0,G,K}$ \Comment{Saved populations}
\State $\mathbf j\gets\Call{Score}{\mathcal P,b_0,S}$
\State $\mathcal E\gets\Call{TopKMin}{\mathcal P,\mathbf j,L}$ \Comment{\textcolor[RGB]{70,130,210}{Adaptability-ranked TAMP}}
\ForAll{$P=(\pi,\theta)\in\mathcal E$}
  \State $\theta'\gets\Call{SV-CMA-ES}{\pi,\theta,\eta_P,\Delta t}$ \Comment{Optimize $\widehat J_{\mathrm{CL}}$}
  \State $P \gets (\pi,\theta')$
\EndFor
\State $\mathbf j_{\mathrm{val}}\gets\Call{Score}{\mathcal E,b_0,S_{\rm val}}$ \Comment{Independent validation rollouts}
\State $P^\star\gets\arg\min_{P\in\mathcal E} (\mathbf j_{\mathrm{val}})_P$ \Comment{\textcolor[RGB]{70,130,210}{Adaptability-refined TAMP}}
\State \Return $(P^\star,\eta_{P^\star})$ 
\end{algorithmic}
\end{algorithm}

\section{Preliminary Experiments and Results}
\label{sec:exps}

\subsection{Hypothesis and Research Questions}
We consider measuring and optimizing the closed-loop execution performance of task and motion plans under uncertainty, given a sensing-and-repair strategy. The \textbf{central hypothesis} is that \textit{such execution performance depends jointly on a plan's ability to tolerate unobserved uncertainty and adjust to observed deviations, rather than on robustness or visibility alone. This adaptability can be efficiently estimated through uncertainty sampling and approximate local repair exploiting TAMP's hierarchical structure and constraint dependencies.}

\noindent\textbf{RQ1:} 
Can our adaptability estimation better predict the actual closed-loop execution performance of nominal TAMP plans?

\noindent\textbf{RQ2:} Can integrating adaptability into TAMP improve closed-loop execution performance while maintaining efficiency?

\noindent\textbf{RQ3:} Under what conditions of uncertainty and adaptation capability does our approximation favor more adaptable plans?

\subsection{Packing under Uncertainty}
We consider a controlled packing task in which a robot packs several irregular blocks into a square bin.
Gaussian pose noise is introduced for each placement.
A camera resolves pose uncertainty by observing QR codes on the blocks, which vary in height and may be occluded by other blocks or bin walls.
To partially answer RQ1 and RQ2, we conduct experiments on 50 problem instances, generating 4,000 nominal plans per instance by combining 40 feasible packing layouts solved using SV-CMA-ES with 100 randomly sampled packing orderings.
Each plan is evaluated through 100 closed-loop execution trials under a sense-then-replan strategy. 
We conduct two groups of experiments to evaluate (1) how accurately the ranking criteria predict ground-truth execution performance rankings and (2) how adaptability-aware TAMP performs compared with alternative baselines. 

\begin{figure*}[t]
  \centering
  \includegraphics[width=0.97\linewidth]{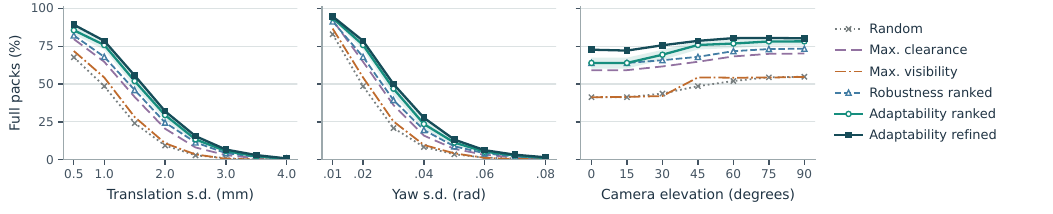}
  \vspace{-0.3cm}
  \caption{\textbf{Packing results.} Full-pack success rates of different methods across varying uncertainty levels and camera elevation angles. }
  \label{fig:packing-sweeps}
  \vspace{-0.6cm}
\end{figure*}

\noindent\textbf{Results.}
Table~\ref{tab:packing} compares three estimation criteria under pose noise (1\,mm translational and 0.02\,rad rotational std): \textit{robustness}, which evaluates expected constraint violations without repair; \textit{visibility}, which measures the probability of observing placed blocks; and \textit{adaptability}, our proposed method. 
The results demonstrate that adaptability outperforms both alternatives in success rate and agreement with ground-truth performance rankings.
Visibility-ranked plans achieve higher visibility but lower success rates and weaker correlation with ground-truth performance.
We also evaluate varying uncertainty levels and camera elevation angles to examine the effect of visibility, as shown in Fig.~\ref{fig:packing-sweeps}.
Both adaptability-ranked and adaptability-refined TAMP outperform the baselines across the tested conditions.
As camera elevation increases, observation-conditioned repair plays an increasingly important role in differentiating execution performance across plans.

\begin{figure}[t]
  \centering
  \includegraphics[width=0.95\linewidth]{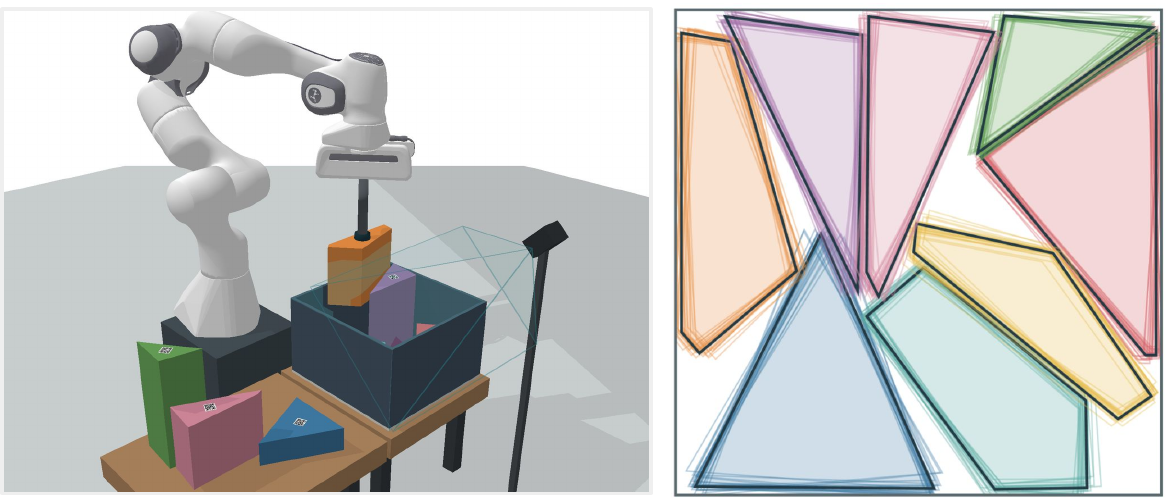}
  \vspace{-0.3cm}
  \caption{\textbf{Visualization of the packing task.} Left: Packing task in simulation. Right: A visualization of the uncertainty of the placement.}
  \label{fig:packing}
  \vspace{-0.3cm}
\end{figure}

\begin{table}[t]
\centering
\caption{Results of Different Criteria for Packing Task.}
\label{tab:packing}
\begin{tabular}{@{}lccc@{}}
\toprule
Ranking criteria & Success Rate & Visibility & Spearman $\rho$ \\
\midrule
Random       & 48.60\% & 60.8\% & - \\
Estimated Robustness   & 67.96\% & 59.4\% & 0.750 \\
Estimated Visibility   & 54.24\% & 77.6\% & 0.181 \\
Estimated Adaptability & 75.78\% & 66.6\% & 0.779 \\
\bottomrule
\end{tabular}
\vspace{-0.3cm}
\end{table}

\begin{figure}[h]
  \centering
  \includegraphics[width=0.97\linewidth]{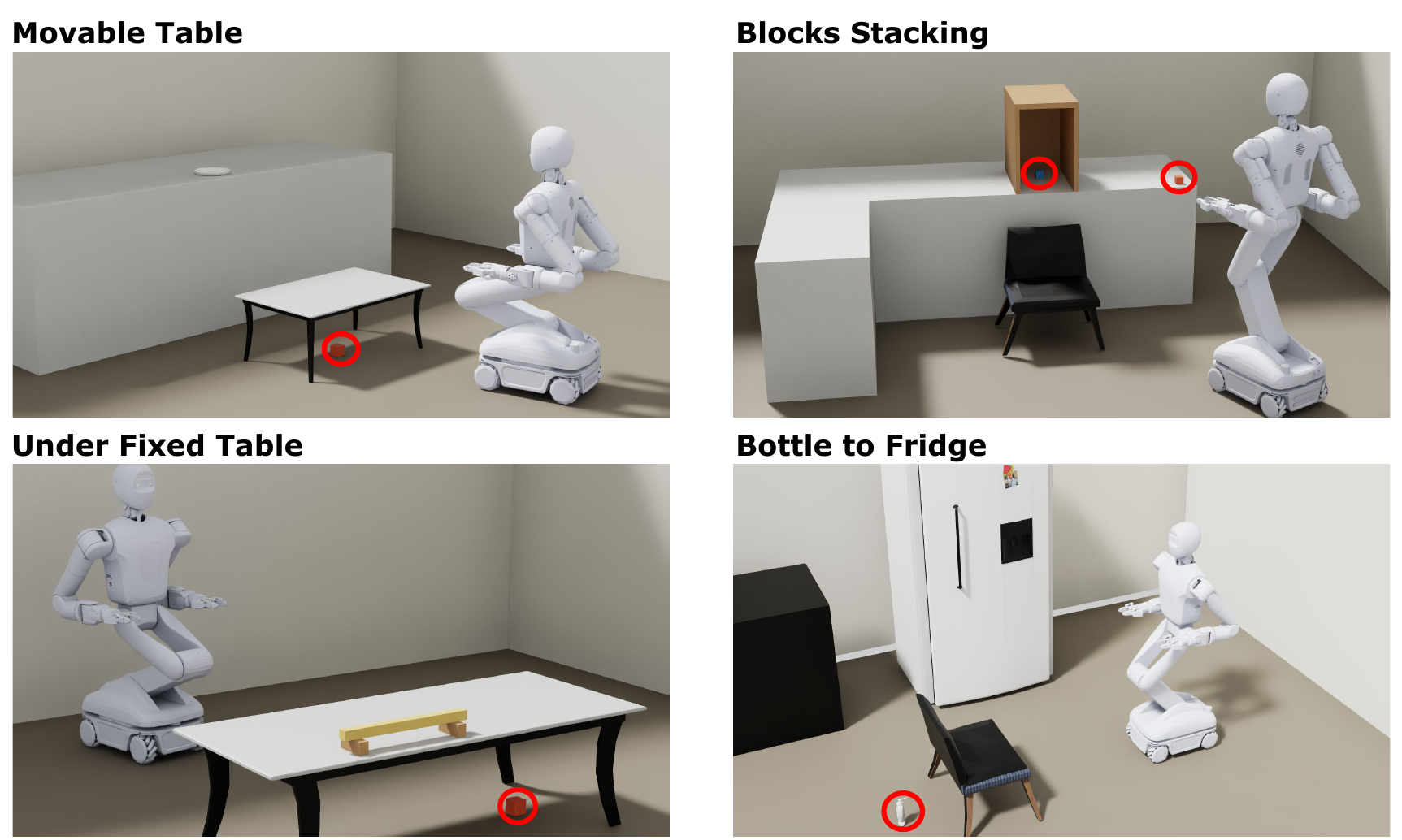}
  \vspace{-0.3cm}
  \caption{\textbf{Mobile Manipulation Tasks.}
  \textit{Movable Table.} The robot must place a cube on a plate. Direct grasping is feasible, but pushing the table aside can increase observation opportunities before grasping.
  \textit{Block Stacking.} The robot must stack a red cube on a blue cube inside a counter recess. Pushing the chair aside may enable a placement configuration from which the blue cube's pose can be re-estimated.
  \textit{Under a Fixed Table.} The robot must place a cube onto the tabletop. Direct grasping is feasible, but sweeping the cube outward with a stick can improve observation opportunities before grasping.
  \textit{Bottle to Fridge.} The robot stores a bottle from the floor in the refrigerator. The chair blocks the opening. The distance and direction in which the robot pushes the chair affect its view of the bottle before grasping.}
  \label{fig:mobile}
  \vspace{-0.5cm}
\end{figure}

\subsection{Mobile Manipulation Domain}

To address RQ2, we evaluate four tasks with an omnidirectional mobile manipulator in Isaac Sim (Fig.~\ref{fig:mobile}). 
Uncertainty arises from object state estimation, base motion, and localization.
The nominal planner searches over task skeletons and uses SV-CMA-ES to optimize base poses, inverse kinematics (IK) warm-start seeds, grasp vector, and push and sweep vectors. It evaluates candidates using IK and collision checks~\cite{sundaralingam2026curobov2}, quasi-static push and sweep models, and base and leg motion planning. Arm trajectories are planned lazily.
Myopic TAMP takes the first feasible plan. 
Each ranking or refinement method needs additional time searching for 40 feasible plans per task, and follows \ref{alg:adatamp} to generate plans. refined method resumes SV-CMA-ES from its highest-ranked plan with a 10\,s budget. All seven methods use the same sensing-and-replan strategy with 300\,s execution budget and 10 seeds per task. Experiments are conducted on a single NVIDIA RTX 4090 GPU laptop.

\noindent\textbf{Results.}
As shown in Table~\ref{tab:mobile}, adaptability-ranked and adaptability-refined TAMP achieve higher success rates than the baselines, suggesting that adaptability better predicts closed-loop execution performance than robustness or visibility alone.
Adaptability ranking and refinement incur average planning overheads of 26.0\,s and 36.1\,s (10.3\% and 14.2\% of the total task time, respectively), including the generation and scoring of 39 additional plans.
Despite this overhead, the mean total task time (planning and execution) remains comparable to that of the baselines.

\begin{table}[t]
\centering
\caption{Mobile manipulation Results. }
\label{tab:mobile}
\begin{tabular}{@{}lrrr@{}}
\toprule
Method & SR & \shortstack[r]{Mean task\\time (s)} & \shortstack[r]{Additional planning\\/ task time} \\
\midrule
Myopic, closed loop & 17.5\% & 275.6 & 0.0\% \\
Robustness ranked & 17.5\% & 288.8 & 5.6\% \\
Robustness refined & 22.5\% & 291.4 & 8.9\% \\
Visibility ranked & 50.0\% & 235.8 & 10.3\% \\
Visibility refined & 55.0\% & 220.1 & 15.7\% \\
Adaptability ranked & 72.5\% & 251.7 & 10.3\% \\
Adaptability refined & 77.5\% & 253.9 & 14.2\% \\
\bottomrule
\end{tabular}
\vspace{-0.7cm}
\end{table}

\section{Extension Plans}
\label{sec:extension}
In this abstract, we conduct preliminary experiments to partially address RQ1 and RQ2.
Due to space limitations, additional results and in-depth analyses are omitted.
Here, we outline three main extensions planned for the full paper.

\noindent\textbf{\textit{a) Additional Tasks, Methods, and Real-World Experiments.}}
We will expand the diversity of mobile manipulation tasks by considering longer horizons, more objects, varying levels and types of uncertainty, and additional constraint types to more comprehensively address our research questions.
We will also compare with belief-space methods \cite{curtis2024partially} to empirically analyze the strengths and limitations of each paradigm.
Another promising method is to integrate adaptability estimation with agentic robotics, using agentic guidance as a prior to generate potentially more adaptable nominal plans and our estimator to efficiently evaluate their closed-loop execution performance under uncertainty.
Building on our existing real-world infrastructure, we will conduct extensive real-robot experiments to evaluate our method under realistic state estimation and execution uncertainty.

\noindent\textbf{\textit{b) Validation of Adaptability Estimation and Failure Analysis.}} We will compare our local repair approximation against Monte Carlo rollouts with actual execution-time replanning to quantify the trade-off between prediction accuracy and computational efficiency. We will further conduct quantitative and qualitative analyses of successes and failures across varying levels of uncertainty, geometric constraint complexity, and repair budgets to identify when and why adaptability estimation offers advantages over robustness or visibility alone, and characterize the limitations of our approximation.

\noindent\textbf{\textit{c) Implementation Details and Practical System Design.}}
We will document implementation details for packing and mobile manipulation, including domain modeling, constraint solving, observation and transition models, and parallelized sampling and constraint evaluation.
We will also detail the real-world robotic infrastructure and deployment setup.

\bibliographystyle{IEEEtranN}
\bibliography{references}

\end{document}